\documentclass[lettersize,journal]{IEEEtran}
\usepackage{amsmath,amsfonts, amssymb}
\usepackage{algorithm}
\usepackage{algpseudocode}
\usepackage{array}
\usepackage[caption=false,font=normalsize,labelfont=sf,textfont=sf]{subfig}
\usepackage{textcomp}
\usepackage{stfloats}
\usepackage{url}
\usepackage{hyperref}
\usepackage{verbatim}
\usepackage{graphicx}
\usepackage{cite}
\usepackage[table]{xcolor}
\usepackage{xcolor}
\usepackage{booktabs}
\usepackage{multirow}
\usepackage{booktabs,makecell}
\usepackage{colortbl}
\usepackage{tabularx}
\usepackage[most]{tcolorbox}
\usepackage{listings}
\definecolor{bestblue}{RGB}{204,229,255}       % 最优：浅蓝
\definecolor{secondyellow}{RGB}{255,247,200}   % 次优：淡黄

\definecolor{scenarioC}{HTML}{E74C3C}     % S - 珊瑚红
\definecolor{paramC}{HTML}{9B59B6}        % P - 紫色
\definecolor{varC}{HTML}{3498DB}          % V - 天蓝
\definecolor{constC}{HTML}{2ECC71}        % C - 翠绿
\definecolor{objC}{HTML}{E67E22}          % O - 南瓜橙
\definecolor{modelC}{HTML}{996515}        % M & I - 暗金色
\definecolor{outerBg}{HTML}{FDF2E9}       % 大框背景
\definecolor{titleC}{HTML}{A0522D}

\newcommand{\tS}[1]{{\color{scenarioC}#1}}
\newcommand{\tP}[1]{{\color{paramC}#1}}
\newcommand{\tV}[1]{{\color{varC}#1}}
\newcommand{\tC}[1]{{\color{constC}#1}}
\newcommand{\tO}[1]{{\color{objC}#1}}

\newcommand{\best}[1]{\cellcolor{bestblue}\textbf{#1}}
\newcommand{\second}[1]{\cellcolor{secondyellow}#1}

\DeclareRobustCommand{\legendbox}[1]{%
  \textcolor{#1}{\rule{0.8em}{0.8em}}%
}

\begin{document}

\title{Step-Opt++: Evolutionary Data Synthesis and Solver-Verified Learning for LLM-Based Optimization Modeling}

\author{Junran~Pan,
        Yang~Wu,
        Yifan~Zhang,
        Yang~Huang,
        Ning~Xu,
        and~Jian~Cheng
\thanks{Junran Pan, Yang Wu, Yang Huang and Ning Xu are with the Institute of Automation, Chinese Academy of Sciences, Beijing 100190, China.}%       
\thanks{Yifan Zhang and Jian Cheng are with the Institute of Automation, Chinese Academy of Sciences, Beijing 100190, China, and also with the University of Chinese Academy of Sciences, Beijing 100049, China (e-mail: yfzhang@nlpr.ia.ac.cn).}%
\thanks{Corresponding authors: Yifan Zhang.}%
}% <-this % stops a space



\maketitle

\begin{abstract}
Large Language Models (LLMs) have been increasingly applied to automated optimization modeling in Operations Research (OR). However, three challenges limit their reliability on complex tasks: 1) existing training corpora are dominated by structurally simple formulations and offer limited exposure to problems involving intricate logical couplings, mixed-integer variables, or nonlinear terms; 2) generated solver code frequently executes without error yet silently deviates from the intended specification, a class of semantic failures that standard execution-based validation cannot detect; and 3) reinforcement learning from solver feedback receives little positive signal on hard problems, for which a group of sampled solutions rarely contains a correct one.
We propose Step-Opt++, a framework that addresses these issues by learning only from verified experience, at the level of both data generation and policy training. An Evolutionary Data Synthesis (EDS) mechanism, governed by a meta-controller Planner, evolves a small seed pool into a structurally diverse corpus through targeted strategies that progressively introduce complex modeling elements. A Dual-Reflector then verifies both problem descriptions and solver implementations, filtering out instances that are executable yet semantically misaligned.
On the resulting corpus, the model is warmed up by supervised fine-tuning and then refined with Self-Imitation GRPO (SI-GRPO), which locally repairs failed rollouts by resampling from execution-guided truncation points and imitates solver-verified fixes with difficulty-aware weights, distilling solutions discovered through local search and solver feedback into single-pass generation.
Experiments on seven benchmarks show that Step-Opt++ built on Qwen3-8B attains an average accuracy of 81.76\%, compared with 70.24\% for the state-of-the-art (SOTA) specialized baseline, and ablation studies quantify the contribution of each component of the data synthesis and of the two-stage training paradigm.
\end{abstract}

\begin{IEEEkeywords}
Optimization modeling, large language models, data synthesis, reinforcement learning, mixed-integer programming.
\end{IEEEkeywords}

\section{Introduction}
\label{label:intro}
\IEEEPARstart{O}{ptimization} modeling, the process of translating real-world planning, scheduling, and resource-allocation problems into mathematical programs, is a core step in applying Operations Research (OR) at scale~\cite{orsurvey}. 
In applications across economics, engineering, and computer science, practitioners must systematically map informal problem specifications and heterogeneous data into well-posed mathematical programs with explicitly defined decision variables, constraints, and objective functions~\cite{or_example1,or_example2,or_example3}. 
Although modern solvers and algorithmic techniques can often handle the resulting linear, mixed-integer, and nonlinear programs efficiently~\cite{copt, scip}, constructing an appropriate formulation in the first place remains a demanding and error-prone task. 
Building and maintaining models for large, noisy, and rapidly evolving applications can require substantial expert effort per use case, where even a single missing constraint or misinterpreted parameter can lead to infeasible solutions or hidden cost overruns~\cite{chain-of-expert}.

Recent advances in Large Language Models (LLMs) have opened a promising direction for automating this labor-intensive process~\cite{gpt4, optimus, orsurvey}. By bridging the semantic gap between natural language and formal mathematics, LLMs can interpret semi-structured inputs such as parameter tables and generate executable solver code~\cite{optimus, optibench}. 
While early studies report promising results on standard linear benchmarks~\cite{nl4opt, mamo}, a critical reliability gap emerges when moving toward complex mixed-integer and nonlinear scenarios. Current paradigms, whether data-centric supervised fine-tuning~\cite{orlm, llmopt, optmath, stepopt} or solver-informed reinforcement learning~\cite{chen2025solver, steporlm}, struggle to generalize to tasks involving nonlinearities, intricate logical rules, and complex tabular data. 
This disparity is evident across public benchmarks: methods that approach saturation on elementary problems such as NL4Opt~\cite{nl4opt} degrade sharply on IndustryOR~\cite{orlm} and OptMATH~\cite{optmath}, which feature mixed-integer and nonlinear formulations. Such degradation exposes limitations in how training data is synthesized, how semantic correctness is verified, and how a policy is trained from solver feedback.

\begin{figure}[!t]
\centering
\setlength{\parindent}{0pt}
\begin{tcolorbox}[
    colframe=gray!60,
    colback=outerBg,
    boxrule=1.5pt,
    arc=4pt,
    left=2pt, right=2pt, top=2pt, bottom=2pt,
    boxsep=0pt,
    width=1\linewidth
]

% Problem Description q
\begin{tcolorbox}[
    title={\centering\small\bfseries Problem Description $q = ({\color{scenarioC}\mathcal{S}}, {\color{paramC}\mathcal{P}}, {\color{varC}\mathcal{V}}, {\color{objC}\mathcal{O}}, {\color{constC}\mathcal{C}})$},
    colframe=gray!70!black,
    coltitle=titleC,
    colbacktitle=gray!10,
    colback=white,
    boxrule=0.8pt,
    left=4pt, right=4pt, top=2pt, bottom=2pt,
    sharp corners,
    fontupper=\small
]

\tS{A furniture manufacturer operates two production plants (P1, P2) to fulfill monthly orders for three products: chairs, desks, and cabinets.} \tP{The unit production costs (in dollars) and monthly capacities are:}
\vspace{-2pt}
\begin{center}
\small
{\color{paramC}
\begin{tabular}{lccc}
\toprule
% \makecell 默认就是居中对齐，并支持内部换行
\makecell{Plant} & \makecell{Unit Costs \\ (Chair, Desk, Cabinet)} & \makecell{Capacity} & \makecell{Setup Cost} \\
\midrule
P1 & 10, 12, 15 & 100 & 500 \\
P2 & 14, 11, 13 & 120 & 400 \\
\bottomrule
\end{tabular}
}
\end{center}
\vspace{-2pt}
\tP{Monthly demands are 60 chairs, 50 desks, and 40 cabinets.} \tC{To justify setup costs, any active plant must manufacture at least two product types.} \tV{The goal is to determine the optimal activation and production plan,} \tO{minimizing total costs.}

\end{tcolorbox}

\vspace{-14pt}

% Mathematical Model M
\begin{tcolorbox}[
    title={\centering\small\bfseries Mathematical Model ${\color{modelC}\mathcal{M}}$},
    colframe=gray!70!black,
    coltitle=titleC,
    colbacktitle=gray!10,
    colback=white,
    boxrule=0.8pt,
    left=4pt, right=4pt, top=2pt, bottom=2pt,
    sharp corners,
    fontupper=\small
]
{\color{modelC}
\vspace{-10pt}
\begin{align*}
\min \quad
& \sum_{i=1}^{2}\sum_{j=1}^{3} c_{ij} x_{ij} + \sum_{i=1}^{2} f_i z_i
&& \text{(Total cost)}\\[-2pt]
\text{s.t.}\quad
& \sum_{j=1}^{3} x_{ij} \le \text{Cap}_i \cdot z_i, \quad \forall i
&& \text{(Capacity limit)}\\[-2pt]
& \sum_{i=1}^{2} x_{ij} \ge D_j, \quad \forall j
&& \text{(Demand satisfaction)}\\[-2pt]
& y_{ij} \le x_{ij} \le \text{Cap}_i \cdot y_{ij}, \quad \forall i,j
&& \text{(Production-assignment)}\\[-2pt]
& y_{ij} \le z_i, \quad \forall i,j
&& \text{(Activate-link)}\\[-2pt]
& \sum_{j=1}^{3} y_{ij} \ge 2 z_i, \quad \forall i
&& \text{(At least 2 products)}\\[-2pt]
& x_{ij} \in \mathbb{Z}_{\ge 0}, \; z_i, y_{ij}\in\{0,1\}
&& \text{(Variable domains)}
\end{align*}
}
\vspace{-12pt}
\end{tcolorbox}

\vspace{-14pt}

% Solver Code I
\begin{tcolorbox}[
    title={\centering\small\bfseries Solver Code ${\color{modelC}\mathcal{I}}$},
    colframe=gray!70!black,
    coltitle=titleC,
    colbacktitle=gray!10,
    colback=white,
    boxrule=0.8pt,
    left=4pt, right=4pt, top=-5pt, bottom=-5pt,
    sharp corners,
    fontupper=\small
]
\begin{lstlisting}[breaklines=true]
import coptpy as cp
env=cp.Envr();m=env.createModel("Furn")
cost=[[10,12,15],[14,11,13]];cap=[100,120];fix=[500,400];dem=[60,50,40]
x=m.addVars(2,3,vtype=cp.COPT.INTEGER,nameprefix="x")
y=m.addVars(2,3,vtype=cp.COPT.BINARY,nameprefix="y")
z=m.addVars(2,vtype=cp.COPT.BINARY,nameprefix="z")
obj=cp.quicksum(cost[i][j]*x[i,j] for i in range(2) for j in range(3))
obj += cp.quicksum(fix[i]*z[i] for i in range(2))
m.setObjective(obj,cp.COPT.MINIMIZE)
for j in range(3):
    m.addConstr(x.sum("*",j)>=dem[j])
for i in range(2):
    m.addConstr(cp.quicksum(x[i,j] for j in range(3))<=cap[i]*z[i])
    m.addConstr(y.sum(i,"*")>=2*z[i])
    for j in range(3):
        m.addConstr(x[i,j]>=y[i,j])
        m.addConstr(x[i,j]<=cap[i]*y[i,j])
        m.addConstr(y[i,j]<=z[i])
m.solve()
\end{lstlisting}
\end{tcolorbox}

\vspace{-14pt}

% Optimal Value y*
\begin{tcolorbox}[
    title={\centering\small\bfseries Optimal Value $y^*$},
    colframe=gray!70!black,
    coltitle=titleC,
    colbacktitle=gray!10,
    colback=white,
    boxrule=0.8pt,
    left=6pt, right=6pt, top=0pt, bottom=0pt,
    sharp corners
]
\centering
{\bfseries $y^* = \$2571$}
\end{tcolorbox}

\end{tcolorbox}

\vspace{0pt}
\centering\small
{\color{scenarioC}\rule{6pt}{6pt}} \textbf{S}: Scenario \quad
{\color{paramC}\rule{6pt}{6pt}} \textbf{P}: Parameters \quad
{\color{varC}\rule{6pt}{6pt}} \textbf{V}: Variables \quad
{\color{objC}\rule{6pt}{6pt}} \textbf{O}: Objective \quad
{\color{constC}\rule{6pt}{6pt}} \textbf{C}: Constraints \quad
{\color{modelC}\rule{6pt}{6pt}} \textbf{M/I}: Model \& Code

\caption{An optimization instance in the structured representation used by Step-Opt++. The problem description $q$ is decomposed into five color-coded spans (scenario, parameters, variables, objective, and constraints), which align with the mathematical model $\mathcal{M}$, the solver code $\mathcal{I}$, and the solver-verified optimal value $y^*$.}
\label{fig:instance}
\end{figure}

Despite recent progress, three challenges continue to limit the reliability of automated optimization modeling. 
The first lies in data synthesis. Existing pipelines rely largely on static transformations such as template filling and paraphrasing~\cite{orlm, llmopt}, which produce homogeneous corpora dominated by simple linear programs and rarely cover mixed-integer or nonlinear models with logical couplings or tabular parameters. Models trained on such corpora therefore fail to acquire the reasoning needed for large problems with intricate structure. 
The second is the verification of semantic correctness. A generated model may execute without error and return a feasible solution while still misinterpreting the problem, for instance by omitting a cardinality constraint that requires exactly $K$ variables to be active. Because standard validation checks only whether the code runs, such \emph{silent failures} go undetected and the underlying logic errors remain uncorrected. 
The third concerns learning from solver feedback. Reinforcement learning with solver rewards optimizes functional correctness directly~\cite{chen2025solver, steporlm}, but policy optimization over groups of sampled rollouts can learn only from the solutions it happens to generate~\cite{grpo, dapo}. On hard problems, a sampled group often contains no correct solution, so the policy learns at most which failure is less severe and never observes a correct formulation~\cite{luffy, scafgrpo}. Training therefore provides the least guidance precisely on the problems where improvement is most needed.

To address these challenges, we propose Step-Opt++, a unified framework built on the principle that the model should learn only from verified experience, both when training data are generated and when the policy is trained. 
For data generation, an Evolutionary Data Synthesis (EDS) mechanism uses a Planner as a meta-controller to evolve a small pool of seed instances into families of structurally rich variants through targeted evolution strategies~\cite{wizardlm, milpevolve}, introducing mixed-integer and nonlinear components, logical couplings, and tabular parameters with gradually increasing complexity. A Dual-Reflector then validates the problem description and the solver code of each instance step by step~\cite{stepopt, gu2024survey}, discarding instances that execute successfully yet are semantically misaligned and thereby removing silent failures from the corpus. On this verified corpus, the model is trained in two stages. 
Supervised fine-tuning (SFT) first instills basic modeling patterns, after which Self-Imitation Group Relative Policy Optimization (SI-GRPO) addresses the sparsity of success~\cite{sil, grpo}. Rather than discarding failed rollouts, SI-GRPO repairs them by retaining the output that precedes the error and resampling the remainder from the current policy~\cite{quest, qalign}, with truncation points restricted to a region determined by execution feedback. Repairs that pass solver verification are imitated with a weight that increases with the difficulty of the originating group, so that solutions the policy can reach only with local search and solver assistance are gradually distilled into the policy itself, and no search is needed at inference time~\cite{exit, alphazero}.

Our contributions are summarized as follows.
\begin{enumerate}
\item We develop a verified data synthesis pipeline for optimization modeling. An Evolutionary Data Synthesis (EDS) mechanism, guided by a Planner that profiles dataset complexity, evolves a small seed pool into training data that cover mixed-integer and nonlinear formulations with logical couplings and tabular parameters, while a Dual-Reflector audits both the problem descriptions and the solver code to remove silent failures from the corpus.
\item We propose SI-GRPO, which extends group relative policy optimization with local resampling of failed rollouts guided by execution feedback and an adaptively weighted self-imitation objective on repairs verified by the solver. It provides positive learning signals on queries for which no sampled rollout is correct.
\item We conduct extensive experiments on seven benchmarks ranging from elementary linear programs to industrial problems, comparing Step-Opt++ with general-purpose LLMs, agentic methods, and specialized LLMs for optimization modeling, and we analyze the contribution of each component of the data pipeline and the training procedure.
\end{enumerate}

The remainder of this article is organized as follows. Section~\ref{label:related_work} reviews LLMs for optimization modeling, synthetic data for training LLMs, and reinforcement learning with verifiable rewards. Section~\ref{sec:problem_formulation} formalizes the structured instance representation, the dataset complexity profile, and the modeling task. Section~\ref{sec:method} presents the Step-Opt++ framework, including the evolutionary data synthesis pipeline, the Dual-Reflector, and the two-stage training procedure. Section~\ref{sec:experiment} reports the experimental results and analyses. Section~\ref{sec:conclusion} concludes the article.

\begin{figure*}[t]
\begin{center}
\centerline{\includegraphics[width=1.0\linewidth, trim=0cm 0cm 0cm 0cm, clip]{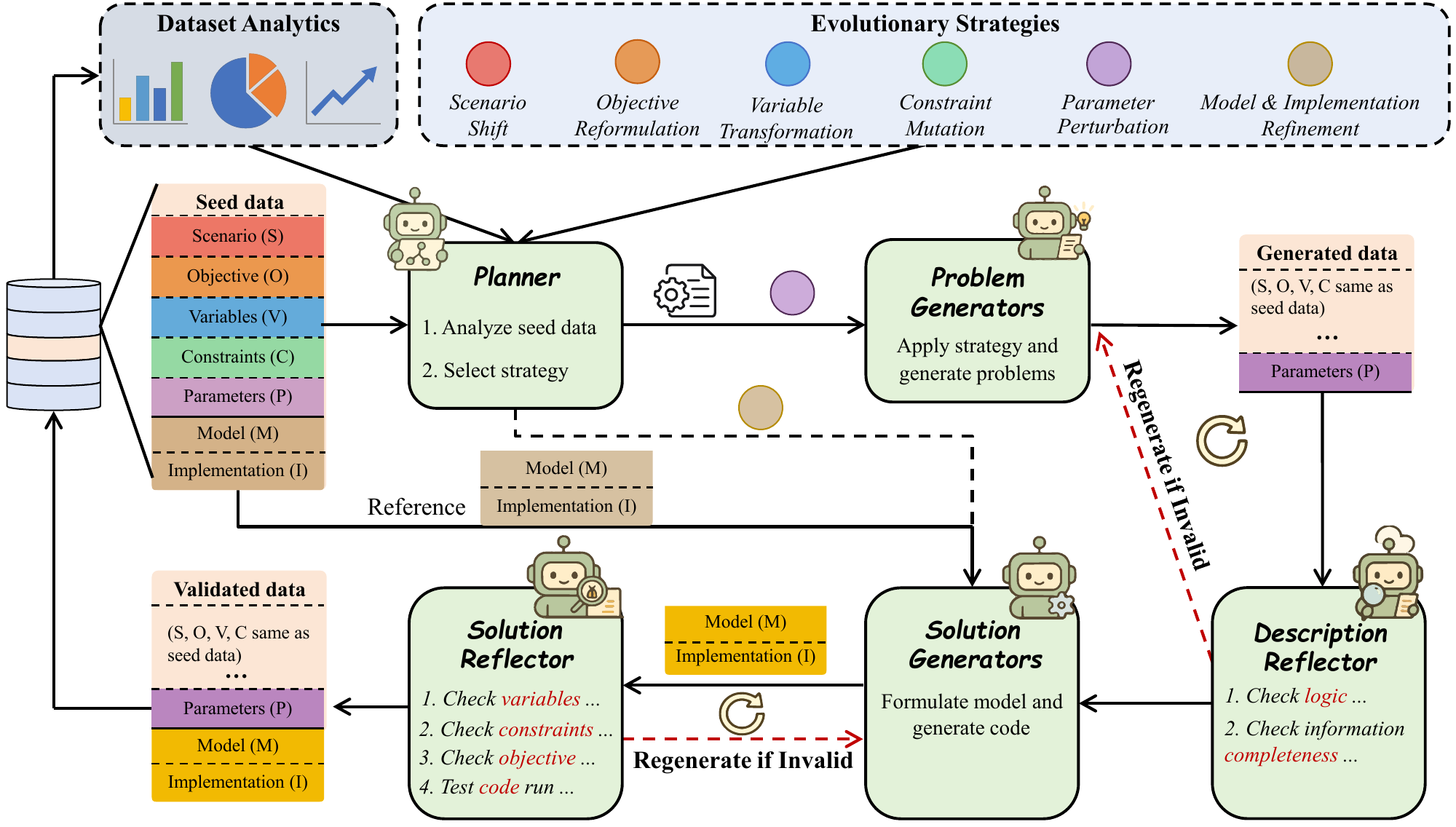}}
\caption{Overview of the evolutionary data synthesis pipeline of Step-Opt++. The Planner profiles the current dataset and selects a seed instance and an evolutionary strategy. The Problem Generators evolve the targeted span of the description, which the Description Reflector audits. The Solution Generators then patch the model and code, and the Solution Reflector checks the result against the description and by execution. Invalid outputs are regenerated with feedback, and validated instances are added back to the data pool.}
\label{fig:framework}
\end{center}
\vskip -0.2in
\end{figure*}

\section{Related Work}
\label{label:related_work}

\subsection{LLMs for Optimization Modeling}
\label{subsec:rw_modeling}

\textit{Prompting and agentic methods.}
The NL4Opt competition~\cite{nl4opt} established the task of translating natural-language problem descriptions into optimization formulations.
With general-purpose LLMs, a first family of methods keeps the model frozen and structures its inference~\cite{orsurvey}.
Beyond step-by-step prompting~\cite{cot}, Chain-of-Experts~\cite{chain-of-expert} coordinates role-specialized agents under a conductor, and OptiMUS~\cite{optimus} organizes formulation, coding, and debugging in a modular agent for (mixed-integer) linear programs.
Search-based variants explore the space of formulations more systematically: Astorga \textit{et al.}~\cite{autoformulation} cast formulation as a search over a hierarchical hypothesis space explored with Monte Carlo tree search, with the LLM acting both as a generator and as an evaluator of candidates, and OptiTree~\cite{optitree} searches a tree of problem categories to decompose a problem adaptively into simpler subproblems and to assemble the corresponding modeling thoughts.
These methods require no training, but their accuracy is bounded by the modeling ability of the backbone, and they leave the model itself unchanged.

\textit{Learning-based methods.}
A second family specializes an open-source LLM for the task.
ORLM~\cite{orlm}, LLMOPT~\cite{llmopt}, OptMATH~\cite{optmath}, ReSocratic~\cite{optibench}, and Step-Opt~\cite{stepopt} fine-tune a model on synthesized problem--solution pairs with a supervised objective. They differ mainly in how the training data are constructed.
Supervised training, however, imitates a single reference solution and gives no credit to equivalent formulations.
More recent work therefore optimizes functional correctness directly with reinforcement learning.
SIRL~\cite{chen2025solver} uses the solver as an objective verifier and derives rewards from executing the generated code and inspecting the resulting model.
StepORLM~\cite{steporlm} complements the outcome reward with process supervision: a policy and a generative process reward model are improved jointly, and the reward model can additionally be used as a verifier at inference time.
OR-R1~\cite{orr1} follows supervised fine-tuning on a small labeled set with test-time group relative policy optimization on unlabeled problems, and DeepOR~\cite{deepor} combines synthesized reasoning data with reinforcement learning to train a deep reasoning model for optimization modeling.

\subsection{Synthetic Data for Training LLMs}
\label{subsec:rw_data}

Synthesizing training data with LLMs has become a standard way to adapt models to domains in which annotated data are scarce. 
Self-Instruct~\cite{self-instruct} bootstraps instruction data from a small seed set through generation and filtering, and subsequent methods pursue more difficult or more diverse data. Evol-Instruct~\cite{wizardlm} rewrites instructions step by step into more complex ones, OSS-Instruct~\cite{example_of_related_work1} seeds generation with snippets of open source code, and JiuZhang3.0~\cite{example_of_related_work5} trains a small dedicated model to synthesize mathematical problems. Because synthesized data inherit the errors of the generator, these pipelines typically rely on execution checks or LLM judges for quality control~\cite{gu2024survey}, and self-reflection on failed attempts has also served as a feedback signal~\cite{reflexion}. 
Data synthesis plays an equally central role in optimization modeling, where annotating problems requires expert effort~\cite{orsurvey}. Existing pipelines can be grouped by the direction in which a training pair is produced. Forward methods start from a seed problem and generate new descriptions together with their solutions. OR-Instruct~\cite{orlm} expands seed scenarios and augments them by altering objectives and constraints, rephrasing, and varying modeling techniques, while LLMOPT~\cite{llmopt} synthesizes data around a unified definition of five problem elements. Reverse methods instead start from the formal side. ReSocratic~\cite{optibench} generates a formal demonstration and translates it back into a question in natural language, and OptMATH~\cite{optmath} generates problem data from curated instance generators with controllable complexity, translates them back into descriptions, and retains only the samples that pass forward modeling through rejection sampling. 
Beyond modeling from natural language, MILP-Evolve~\cite{milpevolve} applies an evolutionary procedure driven by LLMs~\cite{wu2025evolutionary} to generate diverse classes of mixed-integer linear programs for training learned solvers~\cite{wu2022learning, li2021deep}. Step-Opt~\cite{stepopt} combines iterative problem generation that gradually raises complexity with stepwise validation of the generated data, but it focuses on linear and mixed-integer problems.

\subsection{Reinforcement Learning with Verifiable Rewards}
\label{subsec:rw_rl}

Reinforcement learning with automatically verifiable rewards has become the main approach to improving the reasoning of LLMs after pretraining~\cite{deepseekr1, zhang2026system}. 
Most systems adopt policy gradient methods derived from PPO~\cite{ppo}, and GRPO~\cite{grpo} removes the learned critic by normalizing rewards within a group of rollouts sampled for the same prompt. In code generation, unit tests and execution results serve as the verifier~\cite{coderl, rlef}, and SIRL~\cite{chen2025solver} and StepORLM~\cite{steporlm} carry this paradigm to optimization modeling with the solver as the verifier. 
A known weakness of group methods is that a group with identical rewards yields no gradient, so problems beyond the current ability of the policy remain invisible to training, an instance of the exploration problem under sparse rewards~\cite{hao2024exploration}. Three remedies have been proposed. DAPO~\cite{dapo} filters out such groups and resamples, which stabilizes training but abandons the corresponding prompts. LUFFY~\cite{luffy} mixes demonstrations from a stronger external model into the group so that these prompts still provide signal, and Scaf-GRPO~\cite{scafgrpo} injects progressively more explicit hints into the prompt once learning on a problem stalls and then trains on the resulting guided successes. 
A complementary line of work, rooted in imitation learning~\cite{zare2024survey}, lets an agent learn from its own best experience. Reward-weighted regression~\cite{rwr} fits the policy to past actions with weights that increase with their return, and Self-Imitation Learning~\cite{sil} imitates past trajectories only when their return exceeds the current value estimate. Expert iteration~\cite{exit} and AlphaZero~\cite{alphazero} go further and imitate the output of a search procedure that is stronger than the policy guiding it. 
For language models, this pattern has been applied when a verifier is available, such as a proof checker in formal theorem proving~\cite{polu2023formal}, or when a process reward model can guide tree search to collect better reasoning traces for self-training~\cite{restmcts}. However, these methods either replay trajectories that the policy has already produced, and thus offer nothing on tasks it has never solved, or rely on costly tree search with a learned value or reward model.

\section{Problem Formulation}
\label{sec:problem_formulation}

We formalize automated optimization modeling as a conditional generation task grounded in structured data synthesis.

\subsection{Structured Instance}
Let $\mathcal{D} = \{(x_i, y^*_i)\}_{i=1}^N$ denote a dataset where $y^*$ is the ground-truth optimal value. 
Each instance $x$ is defined as a triplet $x = (q, \mathcal{M}, \mathcal{I})$, decoupling the natural language problem specification $q$ from its formal mathematical model $\mathcal{M}$ and executable solver code $\mathcal{I}$.
Critically, we decompose $q$ into a semantic tuple of five textual spans: $q = (\mathcal{S}, \mathcal{P}, \mathcal{V}, \mathcal{O}, \mathcal{C})$, corresponding to the \textit{Scenario}, \textit{Parameters}, \textit{Variables}, \textit{Objective}, and \textit{Constraints}.
This five-span decomposition supports component-wise evolution and verification: it localizes edits to a targeted span and preserves the remaining context, mitigating semantic drift during synthesis.

Fig.~\ref{fig:instance} exemplifies this decomposition using a furniture manufacturing task. 
As illustrated, the raw problem statement is segmented into color-coded semantic regions---for instance, the Parameters span (highlighted in purple) explicitly encapsulates the tabular cost data.
Crucially, these textual components align strictly with their formal counterparts in $\mathcal{M}$ and $\mathcal{I}$, providing the structural basis for our targeted data evolution.

\subsection{Dataset Complexity Profiling} 
To quantify the diversity and difficulty of the dataset $\mathcal{D}$, we characterize its complexity landscape based on the formal model $\mathcal{M}$ along three structural dimensions: 
(1) \textit{variable scale} ($n_{\text{var}} = |\mathrm{Vars}(\mathcal{M})|$), representing the dimensionality of the search space; 
(2) \textit{constraint density} ($d_{\text{cons}} = \frac{|\mathrm{Cons}(\mathcal{M})|}{n_{\text{var}} + \delta}$), reflecting the tightness of the feasible region; 
and (3) \textit{structural complexity} ($r_{\text{struct}}$), measured as the ratio of advanced logical constraints (e.g., Big-M formulations, indicator constraints) to the total constraint set, distinguishing complex reasoning tasks from simple linear arithmetic.
Here, $\mathrm{Vars}(\mathcal{M})$ and $\mathrm{Cons}(\mathcal{M})$ denote the sets of decision variables and constraints derived from the ground-truth model, respectively.
This profiling serves as the quantitative basis for the Planner (Sec.~\ref{sec:method}), guiding it to identify underrepresented complexity regions and drive the evolutionary curriculum.

\subsection{Task Definition}
The modeling task is to learn a policy $\pi_\theta$ that generates a valid solution tuple $(\hat{\mathcal{M}}, \hat{\mathcal{I}})$ given $q$:
\begin{equation}
    (\hat{\mathcal{M}}, \hat{\mathcal{I}}) \sim \pi_\theta(\cdot \mid q).
\end{equation}
Verification is strictly enforced using $y^*$ as an oracle. 
A generated implementation $\hat{\mathcal{I}}$ achieves Solution Agreement (SA) if its execution result is numerically consistent with $y^*$:
\begin{equation}
    \frac{|\texttt{Execute}(\hat{\mathcal{I}}) - y^*|}{|y^*| + \delta} < \epsilon,
\end{equation}
where $\epsilon$ is a tolerance threshold and $\delta$ ensures numerical stability. 
Here, $\hat{\mathcal{I}}$ is the primary target for verification, while $\hat{\mathcal{M}}$ serves as a structured intermediate representation that bridges natural language and executable code.

\section{Methodology}
\label{sec:method}

\subsection{Framework Overview}
\label{subsec:overview}

Step-Opt++ consists of an evolutionary data engine and a training procedure in two stages, both of which follow the principle of learning only from verified experience. Fig.~\ref{fig:framework} presents the workflow of the data engine, which evolves instances along two dimensions, namely \textit{Problem Logic Evolution}, which modifies the description $q$, and \textit{Solution Strategy Evolution}, which modifies the formal realization $(\mathcal{M}, \mathcal{I})$. In each iteration, a Planner profiles the current dataset and selects a seed instance together with an evolutionary strategy that targets underrepresented features. The generators apply this strategy to the seed, and a Dual-Reflector audits both the evolved description and the resulting solution before the instance enters the data pool (Secs.~\ref{subsec:strategies} and~\ref{subsec:reflector}). The verified corpus is then used for training (Secs.~\ref{subsec:warmup} and~\ref{subsec:sigrpo}). A supervised warm-up first teaches the output format and common modeling patterns, after which SI-GRPO refines the policy by repairing failed rollouts under solver feedback and imitating the repairs that pass solver verification.

\subsection{Evolutionary Synthesis}
\label{subsec:strategies}

Starting from a pool of verified seed instances, the data engine expands the corpus through repeated evolution. In each iteration, the Planner selects a seed and an evolution strategy, the Problem Generators rewrite the targeted span of the seed description, and the Solution Generators update the seed model and code accordingly. The resulting instance is then passed to the Dual-Reflector (Sec.~\ref{subsec:reflector}) and enters the pool only if it passes verification. All strategies follow an \textit{atomic evolution principle}. Motivated by progressive instruction synthesis~\cite{wizardlm}, this principle requires each iteration to modify exactly one logical unit, which in optimization we define as a cohesive modeling element, such as a constraint family, rather than an arbitrary text segment. Complexity therefore grows in small and traceable steps, avoiding sudden jumps in difficulty that would make verification unreliable.

\subsubsection{Evolution Strategies}
We design six strategies that realize the two evolution dimensions introduced in Sec.~\ref{subsec:overview}. Five of them belong to Problem Logic Evolution, and each targets one span of the description $q$.
\begin{itemize}
    \item \textit{Scenario Shift} ($\mathcal{S}$) transfers the problem to a different application domain, for example from healthcare to logistics, which diversifies the terminology while leaving the mathematical structure unchanged.
    \item \textit{Parameter Perturbation} ($\mathcal{P}$) perturbs numerical values and restructures tabular inputs, exposing the model to varied data distributions and formats.
    \item \textit{Variable Transformation} ($\mathcal{V}$) scales the number of decision variables or imposes integrality, for example by turning continuous variables into integer or binary ones, which enlarges the search space.
    \item \textit{Objective Reformulation} ($\mathcal{O}$) changes the optimization goal, for example by reversing the optimization direction, introducing multiple objectives, or adding quadratic terms.
    \item \textit{Constraint Mutation} ($\mathcal{C}$) adds logical requirements such as conditional dependencies or mutual exclusions, as well as nonlinear relations such as quadratic or piecewise constraints, which must be translated from natural language into algebraic constraints.
\end{itemize}
The sixth strategy, \textit{Model \& Implementation Refinement}, belongs to Solution Strategy Evolution. It keeps the description $q$ fixed and reformulates the model with alternative modeling techniques, such as Big-M or indicator constraints, so that the same problem is paired with diverse solver implementations.

\subsubsection{Planner}
Rather than applying strategies uniformly or toward a fixed target, the Planner steers synthesis toward underrepresented regions of the complexity landscape. It maintains a running profile of the corpus along the three structural dimensions $n_{\text{var}}$, $d_{\text{cons}}$, and $r_{\text{struct}}$ defined in Sec.~\ref{sec:problem_formulation}, and in each iteration it selects a strategy that targets the features currently in short supply. For instance, when instances with dense constraints are scarce, the Planner invokes Constraint Mutation, and when the formulation patterns reflected by $r_{\text{struct}}$ are homogeneous, it invokes Model \& Implementation Refinement. The selected strategy also determines the data flow. The five strategies on the description pass through both generators, whereas Model \& Implementation Refinement skips problem generation and invokes only the Solution Generators.

\subsubsection{Problem and Solution Generators}
The Problem Generators produce the evolved description $q'$. To enforce the atomic evolution principle, they keep every span other than the target fixed and instruct the LLM to rewrite only the target span, which prevents semantic drift in the rest of the description. The Solution Generators then derive the realization $(\mathcal{M}', \mathcal{I}')$ through \textit{Incremental Solution Generation}. Instead of writing the model and code from scratch, they take the verified seed realization $(\mathcal{M}, \mathcal{I})$ as a template, locate the parts affected by the new logical unit, and patch only those parts, for example by appending a constraint loop. Because most of the solver structure is inherited from a verified seed, its logic is preserved and the room for errors is much smaller than in generation from scratch.

\subsection{Dual-Reflector Verification}
\label{subsec:reflector}

Errors in synthesized data arise from two sources, namely an evolved description that is itself flawed and a realization that does not faithfully implement the description. The Dual-Reflector places one check at each source. The Description Reflector audits $q'$ before any code is generated, and the Solution Reflector audits $(\mathcal{M}', \mathcal{I}')$ after generation. The former relies on an LLM judge~\cite{gu2024survey}, whereas the latter combines the judge with solver execution. When a check fails, its feedback is returned to the generators and the iteration is retried, up to $N_{\text{retry}}$ attempts.

\subsubsection{Description Reflector}
The Description Reflector prevents ill-posed problems, that is, descriptions that read fluently but are logically unsound. It checks two properties of $q'$. \textit{Logical feasibility} requires the stated conditions to be mutually consistent, ruling out contradictions such as requiring a quantity to be ``at least 5'' and ``at most 3'' at the same time. \textit{Information completeness} requires the description to be self-contained, with every quantity defined explicitly and assigned a concrete value rather than an abstract placeholder. Removing such flaws before code generation avoids spending effort on problems that admit no meaningful solution. Since Model \& Implementation Refinement leaves the description unchanged, instances produced by this strategy bypass the Description Reflector.

\subsubsection{Solution Reflector}
The Solution Reflector verifies that the realization $(\mathcal{M}', \mathcal{I}')$ faithfully implements $q'$, and it is designed in particular to catch the silent failures discussed in Sec.~\ref{label:intro}, in which the code executes successfully but misinterprets the problem. It first executes $\mathcal{I}'$, which must run without runtime errors, and records the returned optimal value $\hat{y}'$. The judge then examines the alignment of the model and code with $q'$ against a structured checklist of critical correspondences, including variable domains (e.g., binary or continuous) and the direction of each constraint. This checklist exposes discrepancies that execution alone cannot reveal, so that only instances whose realization agrees with the description enter the corpus.

Each instance that passes both reflectors is stored together with $\hat{y}'$. This value serves as the reference $y^*$ for scoring rollouts during reinforcement learning, so the training stages described next require no additional annotation.

\subsection{Stage I: Supervised Warm-Up}
\label{subsec:warmup}

Reinforcement learning from solver feedback faces a cold-start problem: the reward is informative only if the policy already produces well-formed, executable outputs sufficiently often.
Stage~I addresses this problem with a supervised warm-up that familiarizes the policy with the required output format, the solver functions, and common modeling patterns.
The warm-up set $\mathcal{D}_{\text{SFT}}$ is drawn from the seed instances and their evolved variants, all of which have passed Dual-Reflector verification (Sec.~\ref{subsec:reflector}).
We minimize the negative log-likelihood of the reference realization $(\mathcal{M}, \mathcal{I})$ given the description $q$,
\begin{equation}
    \mathcal{L}_{\text{SFT}}(\theta) = -\mathbb{E}_{(q, \mathcal{M}, \mathcal{I}) \sim \mathcal{D}_{\text{SFT}}} \left[ \log \pi_\theta(\mathcal{M}, \mathcal{I} \mid q) \right],
\end{equation}
and use the resulting policy $\pi_{\text{SFT}}$ to initialize Stage~II.

\subsection{Stage II: Solver-Verified Self-Imitation GRPO}
\label{subsec:sigrpo}

Supervised training imitates a single reference realization per problem, although a problem admits many equivalent formulations and what ultimately matters is functional correctness.
Stage~II therefore optimizes the policy directly against solver feedback: given a query $q$, the policy generates a candidate realization $o = (\hat{\mathcal{M}}, \hat{\mathcal{I}})$, and the result of executing $\hat{\mathcal{I}}$ is compared with the ground-truth optimal value $y^*$.
We build on Group Relative Policy Optimization (GRPO)~\cite{grpo} and extend it with a self-imitation mechanism that turns failed rollouts into verified positive examples; Algorithm~\ref{alg:sigrpo} summarizes one training iteration.
Training uses a subset $\mathcal{D}_{\text{RL}}$ of the verified instances, whose selection depends on the objective and is therefore described after it, in Sec.~\ref{subsubsec:rl_data}.

\subsubsection{Hierarchical Solver Reward}
\label{subsubsec:reward}
Rather than aggregating several criteria linearly, the reward $R(o, y^*)$ follows the sequential dependencies of verification: a well-formed output is a prerequisite for execution, and successful execution is a prerequisite for a correct optimal value.
We therefore adopt a four-level hierarchical reward,
\begin{equation}
\label{eq:reward}
    R(o, y^*) =
    \begin{cases}
        1, & \text{$\hat{y}$ achieves SA}, \\
        r_{\text{val}}, & \text{executes but fails SA}, \\
        r_{\text{exec}}, & \text{execution error}, \\
        r_{\text{fmt}}, & \text{no extractable code block},
    \end{cases}
\end{equation}
where $\hat{y} = \texttt{Execute}(\hat{\mathcal{I}})$ and $r_{\text{fmt}} < r_{\text{exec}} < r_{\text{val}} < 1$.
Outputs truncated by the generation budget before the code block is closed also receive $r_{\text{fmt}}$.
We use $(r_{\text{fmt}}, r_{\text{exec}}, r_{\text{val}}) = (-0.2,\, 0,\, 0.2)$.
These partial credits order failures by how far the output progresses along the verification chain, which gives the policy a direction of improvement even when no rollout is correct.
The negative value of $r_{\text{fmt}}$ penalizes degenerate or unterminated responses more strongly than programs that at least reach the solver.

\subsubsection{Group Relative Policy Optimization}
\label{subsubsec:grpo}
GRPO dispenses with a separate value network by normalizing rewards within a group of rollouts.
For each $(q, y^*) \in \mathcal{D}_{\text{RL}}$, we sample a group of $G$ outputs $\{o_i\}_{i=1}^{G}$ from the old policy $\pi_{\theta_{\text{old}}}$ and maximize
\begin{equation}
\label{eq:grpo}
\begin{aligned}
    \mathcal{J}_{\text{GRPO}}(\theta) = \mathbb{E}_{q \sim \mathcal{D}_{\text{RL}}, \{o_i\} \sim \pi_{\theta_{\text{old}}}} \Bigg[ \frac{1}{G} \sum_{i=1}^G \bigg( \min \Big( &\rho_i A_i, \\
    \text{clip}(\rho_i, 1-\epsilon_{\text{clip}}, 1+\epsilon_{\text{clip}}) A_i \Big) - \beta_{\text{KL}} &\mathbb{D}_{\text{KL}} \bigg) \Bigg],
\end{aligned}
\end{equation}
where $\mathbb{D}_{\text{KL}}$ is a token-level estimate of the KL divergence between $\pi_\theta$ and the reference policy $\pi_{\text{ref}}$, and the probability ratio $\rho_i$ and the group-normalized advantage $A_i$ are
\begin{equation}
\label{eq:advantage}
    \rho_i = \frac{\pi_\theta(o_i \mid q)}{\pi_{\theta_{\text{old}}}(o_i \mid q)}, \quad
    A_i = \frac{R_i - \text{mean}(\mathbf{R})}{\text{std}(\mathbf{R}) + \delta_{\text{adv}}},
\end{equation}
with $R_i = R(o_i, y^*)$ and $\mathbf{R} = \{R_1, \dots, R_G\}$.
We write $\mathcal{L}_{\text{GRPO}}(\theta) = -\mathcal{J}_{\text{GRPO}}(\theta)$ for the corresponding loss.

Since the advantage in~\eqref{eq:advantage} is group-relative, GRPO learns only from what the group contains.
If the policy solves a query with probability $p$, a group of $G$ rollouts contains no correct one with probability $(1-p)^G$.
Such groups, which arise precisely on hard instances, yield zero advantages if all rollouts fail alike and otherwise favor only the least severe failure, so the policy never observes a correct solution.
Enlarging $G$ is a costly remedy, because every rollout must get the entire formulation and program right from scratch.
Failed rollouts of a warmed-up policy, however, are often near-misses with a sound prefix and a localized error, e.g., a reversed inequality, a mis-indexed summation, or a misused solver API call; repairing such a rollout requires regenerating only the remainder and is cheaper than drawing a fresh sample.

\subsubsection{Execution-Guided Local Resampling}
\label{subsubsec:resample}

We cast the repair of a failed rollout as a search toward the reward-tilted distribution
\begin{equation}
\label{eq:target}
    \pi^{\star}_{\eta}(o \mid q) \;\propto\; \pi_{\theta_{\text{old}}}(o \mid q)\, \exp\!\big(\eta\, R(o, y^*)\big),
\end{equation}
which solves a KL-regularized reward maximization problem around $\pi_{\theta_{\text{old}}}$ and concentrates on the correct outputs of the policy as the inverse temperature $\eta$ grows.
Following Markov chain Monte Carlo methods for reward-shaped text distributions~\cite{quest, qalign}, we use a truncation proposal: given the current state $o$, we draw a truncation point $m \sim u(\cdot \mid o)$, keep the prefix $o_{<m}$, and regenerate the remainder, i.e., $o' = o_{<m} \oplus s$ with $s \sim \pi_{\theta_{\text{old}}}(\cdot \mid q, o_{<m})$, where $\oplus$ denotes concatenation.
Because the suffix is drawn from the policy that defines the prior in~\eqref{eq:target}, the suffix likelihoods cancel in the Metropolis--Hastings ratio, leaving only the reward difference and the ratio of truncation probabilities; evaluating a proposal therefore requires one solver call and no likelihood computation.
Since we only need to reach the mode of $\pi^{\star}_{\eta}$, namely a verified correct output, rather than to sample from it faithfully, we take the limit $\eta \to \infty$ and additionally accept ties, which reduces the acceptance test to
\begin{equation}
\label{eq:accept}
    \text{accept } o' \iff R(o', y^*) \ge R(o, y^*).
\end{equation}
Each chain thus performs a stochastic local search whose reward never decreases, and accepting ties allows it to cross the plateaus of the four-valued reward~\eqref{eq:reward} instead of stalling at its initial state.

A truncation point drawn uniformly over the whole output wastes most proposals, falling either after the error, which is then retained, or far before it, which discards sound content; we therefore restrict the truncation region using the execution feedback.
Truncation points are placed at line beginnings, so that the retained prefix always ends with a complete statement.
Let $o = (\ell_1, \dots, \ell_n)$ be the lines of a failed output, let $c_{\text{beg}}$ and $c_{\text{end}}$ index the opening and closing fences of its code block, and let $\sigma(o)$ denote its feedback state, namely \textsc{Fmt} ($R = r_{\text{fmt}}$), \textsc{Exec} ($R = r_{\text{exec}}$), or \textsc{Sem} ($R = r_{\text{val}}$).
The index $m$ of the first regenerated line is drawn from the uniform distribution $u(\cdot \mid o)$ over
\begin{equation}
\label{eq:cutset}
    \mathcal{K}(o) =
    \begin{cases}
        \{1, \dots, n\}, & \sigma(o) = \textsc{Fmt}, \\
        \{1, \dots, c_{\text{end}} - 1\}, & \sigma(o) = \textsc{Sem}, \\
        \{c_{\text{beg}} + 1, \dots, c_{\text{end}} - 1\}, & \sigma(o) = \textsc{Exec}.
    \end{cases}
\end{equation}
A runtime error originates in the code, so the formulation is kept and only the code is resampled; a semantic error may stem from either the formulation or its implementation, so any line before the closing fence is admissible; and a format failure carries no location information, so the entire response is admissible.
Since $\sigma(o)$ is re-evaluated after every move, the region adapts as the chain progresses; for instance, a chain that moves from \textsc{Exec} to \textsc{Sem} begins to explore cuts in the formulation as well.

For each query, at most $N_{\text{c}}$ rollouts with $R_i < 1$ are drawn uniformly at random as the initial states of independent chains, which run for $N_{\text{r}}$ rounds.
In each round, every active chain generates $N_{\text{p}}$ proposals in a single batch, discards those that exhaust the generation budget without terminating, and compares the best remaining candidate with its current state under~\eqref{eq:accept}.
A chain that reaches $R = 1$ is terminated and yields a \textit{repair} $\tilde{o}$, which consists of a retained prefix of the original rollout followed by the suffixes accepted along the chain.
Greedy acceptance and best-of-$N_{\text{p}}$ selection make the procedure an inexact sampler of~\eqref{eq:target}, which is immaterial here because every repair is certified by the solver.

\begin{algorithm}[!t]
\caption{One Training Iteration of SI-GRPO}
\label{alg:sigrpo}
\begin{algorithmic}[1]
\Require $\mathcal{B} \subset \mathcal{D}_{\text{RL}}$, $\pi_{\theta_{\text{old}}}$, $G$, $N_{\text{c}}$, $N_{\text{r}}$, $N_{\text{p}}$, $\lambda_{\text{SI}}$
\Ensure Updated parameters $\theta$
\State $\mathcal{B}_{\text{fix}} \leftarrow \emptyset$
\For{each $(q, y^*) \in \mathcal{B}$}
    \State Sample $o_1, \dots, o_G \sim \pi_{\theta_{\text{old}}}(\cdot \mid q)$; \ $R_i \leftarrow R(o_i, y^*)$
    \State $w \leftarrow 1 - \frac{1}{G} \sum_{i} R_i$ \Comment{\eqref{eq:weight}}
    \State $\mathcal{C} \leftarrow$ up to $N_{\text{c}}$ random rollouts with $R_i < 1$
    \For{$r = 1, \dots, N_{\text{r}}$}
        \For{each active chain $o \in \mathcal{C}$}
            \State Draw $m_1, \dots, m_{N_{\text{p}}}$ from $\mathcal{K}(o)$ \Comment{\eqref{eq:cutset}}
            \State $o'_p \leftarrow o_{<m_p} \oplus s_p$, \ $s_p \sim \pi_{\theta_{\text{old}}}(\cdot \mid q, o_{<m_p})$
            \State $o^{\dagger} \leftarrow$ best terminated $o'_p$ under $R(\cdot, y^*)$
            \State $o \leftarrow o^{\dagger}$ \textbf{if} $R(o^{\dagger}, y^*) \ge R(o, y^*)$ \Comment{\eqref{eq:accept}}
            \If{$R(o, y^*) = 1$}
                \State Add $(q, o, w)$ to $\mathcal{B}_{\text{fix}}$; deactivate $o$
            \EndIf
        \EndFor
    \EndFor
\EndFor
\State Compute $\mathcal{L}_{\text{GRPO}}$ on the original groups and $\mathcal{L}_{\text{SI}}$ on $\mathcal{B}_{\text{fix}}$
\State Update $\theta$ with $\nabla_{\theta} \big( \mathcal{L}_{\text{GRPO}} + \lambda_{\text{SI}} \mathcal{L}_{\text{SI}} \big)$ \Comment{\eqref{eq:total}}
\end{algorithmic}
\end{algorithm}

\subsubsection{Self-Imitation Objective}
\label{subsubsec:si}
A repair $\tilde{o}_j$ for query $q_j$ is not a sample from $\pi_{\theta_{\text{old}}}(\cdot \mid q_j)$ but from the search-improved distribution induced by the policy, the local search, and the verifier, so inserting it into the importance-weighted surrogate~\eqref{eq:grpo} would be unjustified.
We instead treat it as a supervised target and, following Self-Imitation Learning (SIL)~\cite{sil}, imitate it in proportion to how much it improves on what the policy currently achieves.
SIL weights past experience by the clipped advantage $(R - V(s))_{+}$; since GRPO has no value function, we replace $V(s)$ with the mean reward $\bar{R}_j$ of the original group sampled for $q_j$, which yields
\begin{equation}
\label{eq:weight}
    w_j = \big( R(\tilde{o}_j, y_j^*) - \bar{R}_j \big)_{+} = 1 - \bar{R}_j,
\end{equation}
because every repair has reward $1$.
Over the repairs $\mathcal{B}_{\text{fix}}$ collected in the current iteration, the self-imitation loss is
\begin{equation}
\label{eq:si}
    \mathcal{L}_{\text{SI}}(\theta) = - \frac{1}{|\mathcal{B}_{\text{fix}}|} \sum_{j \in \mathcal{B}_{\text{fix}}} w_j \, \frac{1}{T_j} \sum_{t=1}^{T_j} \log \pi_\theta\big(\tilde{o}_{j,t} \mid q_j, \tilde{o}_{j,<t}\big),
\end{equation}
where $T_j$ is the length of $\tilde{o}_j$ in tokens; the normalization by $T_j$ prevents long completions from dominating the loss.
The weight $w_j \in (0,\, 1 - r_{\text{fmt}}]$ is small for a repair in a group that was already mostly correct, which adds little information, and largest for a group that failed entirely, which is exactly where the GRPO term is least informative.
Up to the length normalization, the gradient of~\eqref{eq:si} is a policy-gradient step with advantage $1 - \bar{R}_j$ on a trajectory from the search-improved distribution, with the group mean acting as a critic-free substitute for the value baseline of SIL.
The overall training objective is
\begin{equation}
\label{eq:total}
    \mathcal{L}(\theta) = \mathcal{L}_{\text{GRPO}}(\theta) + \lambda_{\text{SI}}\, \mathcal{L}_{\text{SI}}(\theta),
\end{equation}
with $\mathcal{L}_{\text{SI}} = 0$ when the iteration yields no repair.

\subsubsection{Mastery-Based Instance Filtering}
\label{subsubsec:rl_data}
Stage~II should not spend rollouts and local search on problems that the warm-up policy already solves.
Let $\mathcal{D}_{\text{pool}}$ denote the verified instances not used for the warm-up, of which Stage~II uses only the description $q$ and the oracle $y^*$.
Before Stage~II begins, we draw for each instance one group of $G$ rollouts $o_1, \dots, o_G \sim \pi_{\text{SFT}}(\cdot \mid q)$ under the sampling configuration of Stage~II and call the instance \textit{mastered} if all rollouts are correct, \textit{unsolved} if none is, and \textit{partially solved} otherwise.
Only the mastered instances are discarded:
\begin{equation}
\label{eq:rl_select}
    \mathcal{D}_{\text{RL}} = \Big\{ (q, y^*) \in \mathcal{D}_{\text{pool}} \;:\; \min_{1 \le i \le G} R(o_i, y^*) < 1 \Big\}.
\end{equation}
These are exactly the instances from which the objective~\eqref{eq:total} cannot learn: in a fully correct group, all advantages in~\eqref{eq:advantage} vanish and no failure is left to repair, so neither loss term receives a signal; equivalently, an instance is kept if and only if its self-imitation weight $1 - \bar{R}$ in~\eqref{eq:weight} is positive.
In contrast to the dynamic sampling of DAPO~\cite{dapo}, which discards prompts with a sampled accuracy of either zero or one, we deliberately keep the unsolved instances: plain GRPO extracts at most a ranking of failure types from them, whereas local resampling can construct their first positive example.
It also acts as a soft difficulty filter: an instance solved with probability $p$ is removed with probability $p^{G}$, which is exactly the probability that visiting it at the start of Stage~II yields an uninformative group.

\section{Experiments}
\label{sec:experiment}

This section compares Step-Opt++ with general-purpose LLMs, agentic methods, and specialized optimization-modeling models (Sec.~\ref{subsec:main_results}), isolates the contribution of each component of the data engine and the training procedure (Sec.~\ref{subsec:ablation}), and analyzes how the gains of SI-GRPO depend on model size, sampling budget, and problem length, together with the behavior of local resampling during training (Sec.~\ref{subsec:analysis}).

\subsection{Experimental Setup}
\label{subsec:setup}

\subsubsection{Benchmarks and Evaluation Metric}
We evaluate on seven test sets drawn from six public benchmarks, which together contain 1{,}979 problems (Table~\ref{tab:benchmarks}).

\begin{itemize}
    \item \textit{NL4Opt}~\cite{nl4opt} consists of elementary linear programming word problems from the NeurIPS 2022 competition and tests basic modeling ability.
    \item \textit{MAMO}~\cite{mamo} provides two subsets: \textit{EasyLP}, with straightforward linear and mixed-integer linear problems, and \textit{ComplexLP}, whose problems have longer descriptions and more intricate constraint structures.
    \item \textit{ComplexOR}~\cite{chain-of-expert} collects complex operations research problems from academic and industrial sources.
    \item \textit{IndustryOR}~\cite{orlm} contains real-world industrial problems of several types and difficulty levels, with heterogeneous and often loosely specified descriptions.
    \item \textit{OptiBench}~\cite{optibench} covers linear and nonlinear problems, each with and without tabular data.
    \item \textit{OptMATH}~\cite{optmath} is a challenging benchmark with long, data-heavy descriptions spanning a broad range of problem classes.
\end{itemize}

\begin{table}[t]
  \centering
  \caption{Evaluation Benchmarks}
  \label{tab:benchmarks}
  \resizebox{\linewidth}{!}{%
  \begin{tabular}{lcl}
    \toprule
    Benchmark & \#Instances & Problem scope \\
    \midrule
    NL4Opt~\cite{nl4opt}              & 245 & LP word problems \\
    ComplexOR~\cite{chain-of-expert}  & 18  & Complex OR problems \\
    MAMO EasyLP~\cite{mamo}           & 642 & LP / MILP \\
    MAMO ComplexLP~\cite{mamo}        & 203 & LP / MILP, complex \\
    IndustryOR~\cite{orlm}            & 100 & Industrial, mixed types \\
    OptiBench~\cite{optibench}        & 605 & Linear and nonlinear, w/ and w/o tables \\
    OptMATH~\cite{optmath}            & 166 & Mixed types, long descriptions \\
    \midrule
    Total                             & 1{,}979 & \\
    \bottomrule
  \end{tabular}%
  }
\end{table}

Following standard protocols~\cite{optmath, chen2025solver}, we report \textbf{pass@1} accuracy: an output is counted as correct if its code $\hat{\mathcal{I}}$ executes successfully and achieves SA (Sec.~\ref{sec:problem_formulation}) with tolerance $\epsilon = 10^{-6}$.
Besides per-benchmark accuracy, we report the micro-average (AVG), i.e., the fraction of all 1{,}979 problems that are solved, so that each benchmark is weighted by its size.

\subsubsection{Baselines}
We compare Step-Opt++ with three groups of methods.

\begin{itemize}
    \item \textit{General-purpose LLMs.} GPT-4~\cite{gpt4}, GPT-4o, DeepSeek-V3, and GPT-5 are prompted zero-shot and reflect general reasoning ability without task-specific training. We also report zero-shot Qwen3-8B~\cite{qwen3}, the default backbone of our model, to quantify the improvement attributable to training.

    \item \textit{Agentic methods.} Chain-of-Thought (CoT)~\cite{cot} elicits step-by-step reasoning before the final formulation. Chain-of-Experts (CoE)~\cite{chain-of-expert} and OptiMUS~\cite{optimus} distribute the task among cooperating agents with specialized roles. All three use DeepSeek-V3 as the underlying model.

    \item \textit{Specialized optimization-modeling LLMs.} This group contains open-source models trained for the task.
    \begin{itemize}
        \item ORLM~\cite{orlm}: LLaMA-3-8B fine-tuned on a semi-automatically synthesized dataset.
        \item LLMOPT~\cite{llmopt}: Qwen2.5-14B fine-tuned to formulate and solve optimization problems.
        \item OptMATH~\cite{optmath}: Qwen2.5-7B fine-tuned on data from a bidirectional synthesis framework.
        \item Step-Opt~\cite{stepopt}: Qwen3-8B fine-tuned on data produced by iterative problem generation with stepwise validation.
        \item SIRL~\cite{chen2025solver}: Qwen2.5-7B trained with solver-informed reinforcement learning.
        \item StepORLM~\cite{steporlm}: Qwen3-8B trained in a self-evolving loop in which the policy co-evolves with a generative process reward model (GenPRM). We report both the policy alone and \textit{StepORLM+GenPRM}, in which GenPRM additionally serves as a process verifier at inference time.
    \end{itemize}
\end{itemize}

All open-source baselines are evaluated with their officially released weights and code, and proprietary models are accessed through their official APIs.

\begin{table*}[t]
  \centering
  \caption{Accuracy (\%) on Seven Optimization Modeling Benchmarks. AVG Is the Micro-Average over All 1{,}979 Problems. \legendbox{bestblue} and \legendbox{secondyellow} Denote the Best and Second-Best Results in Each Column}
  \label{tab:or_main_results}
  \resizebox{\textwidth}{!}{%
    \begin{tabular}{lllcccccccc}
      \toprule
      & Method & Backbone & NL4Opt & ComplexOR & \makecell{MAMO\\EasyLP} & \makecell{MAMO\\ComplexLP} & IndustryOR & OptiBench & OptMATH & AVG \\
      \midrule
      \multirow{5}{*}{\makecell[l]{General-purpose LLMs}}
      & Qwen3-8B         & --                     & 44.08 & 27.78 & 39.56 & 24.14 & 11.00 & 40.66 &  1.20 & 34.11 \\
      & GPT-4            & --                     & 72.65 & 38.89 & 80.84 & 29.56 & 25.00 & 40.99 &  9.64 & 53.21 \\
      & GPT-4o           & --                     & 78.37 & 38.89 & 83.33 & 45.32 & 30.00 & 42.98 & 15.66 & 57.71 \\
      & DeepSeek-V3      & --                     & 81.63 & 44.44 & 85.51 & 47.29 & 30.00 & 49.59 & 13.25 & 60.89 \\
      & GPT-5            & --                     & 75.51 & \second{77.78} & \second{93.77} & 68.97 & 41.00 & 66.45 & \best{45.78} & 73.77 \\
      \midrule
      \multirow{3}{*}{\makecell[l]{Agentic methods}}
      & CoT              & DeepSeek-V3            & 82.86 & 50.00 & 87.23 & 47.29 & 30.00 & 56.03 & 14.46 & 63.72 \\
      & CoE              & DeepSeek-V3            & 83.27 & 61.11 & 89.56 & 48.77 & 30.00 & 56.86 & 11.45 & 64.78 \\
      & OptiMUS          & DeepSeek-V3            & 84.90 & 66.67 & 87.23 & 49.26 & 32.00 & 56.69 & 16.87 & 64.83 \\
      \midrule
      \multirow{7}{*}{\makecell[l]{Specialized\\models}}
      & ORLM             & LLaMA-3-8B             & 83.27          & 66.67           & 86.60 & 43.35 & 29.00 & 49.75 &  8.43 & 60.84 \\
      & LLMOPT           & Qwen2.5-14B            & 84.90          & 27.78           & 91.59 & 37.44 & 32.00 & 57.19 &  6.02 & 63.92 \\
      & OptMATH          & Qwen2.5-7B             & 82.04          & 38.89           & 91.12 & 38.42 & 28.00 & 55.70 & 27.11 & 64.73 \\
      & Step-Opt         & Qwen3-8B               & 84.90          & 66.67           & 88.16 & 63.05 & 35.00 & 53.22 & 15.66 & 65.54 \\
      & SIRL             & Qwen2.5-7B             & \best{95.51}   & 72.22           & 91.43 & 56.16 & 33.00 & 56.53 & 30.12 & 69.38 \\
      & StepORLM         & Qwen3-8B               & \second{94.29} & 72.22           & 89.25 & 55.17 & 39.00 & 57.19 & 12.05 & 67.41 \\
      & StepORLM+GenPRM  & Qwen3-8B               & 93.47          & \best{83.33}    & 91.28 & 62.07 & \second{42.00} & 60.17 & 16.87 & 70.24 \\
      \midrule
      \multirow{6}{*}{\makecell[l]{Step-Opt++\\(ours)}}
      & SFT only           & LLaMA-3-8B           & 85.71          & 61.11       & 86.60 & 68.97 & 34.00 & 58.18 & 17.47 & 67.31 \\
      & + SI-GRPO          & LLaMA-3-8B           & 93.88          & 66.67       & 90.97 & 71.92 & \second{42.00} & 72.73 & 28.92 & 75.90 \\
      & SFT only           & Qwen2.5-7B           & 81.63          & 61.11       & 86.29 & 70.94 & 29.00 & 62.81 & 19.28 & 68.22 \\
      & + SI-GRPO          & Qwen2.5-7B           & 92.65          & 66.67       & 91.43 & \second{79.80} & 38.00 & \second{74.05} & 34.34 & \second{77.36} \\
      & SFT only           & Qwen3-8B             & 85.31          & 50.00       & 88.32 & 72.91 & \second{42.00} & 66.61 & 19.88 & 71.30 \\
      & + SI-GRPO          & Qwen3-8B             & 93.88          & 72.22       & \best{94.39} & \best{87.68} & \best{52.00} & \best{76.86} & \second{44.58} & \best{81.76} \\
      \bottomrule
    \end{tabular}%
  }
\end{table*}

\subsubsection{Implementation Details}

\textit{Data synthesis.} Evolutionary synthesis starts from a seed pool of 780 verified instances. All LLM calls in the synthesis pipeline, for both generation and verification, use DeepSeek-V3. The resulting warm-up set $\mathcal{D}_{\text{SFT}}$ contains 12k instances, and the RL set $\mathcal{D}_{\text{RL}}$, selected by~\eqref{eq:rl_select}, contains 660 instances.

\textit{Training.} We use Qwen3-8B as the default backbone and, to compare with baselines on matching backbones, apply the same pipeline to LLaMA-3-8B~\cite{llama3} and Qwen2.5-7B~\cite{qwen25}. In Stage~I, the model is fully fine-tuned on $\mathcal{D}_{\text{SFT}}$ for 3 epochs with a batch size of 64. In Stage~II, the warm-up policy is trained with SI-GRPO using a group size of $G = 8$ and the reward values given in Sec.~\ref{subsubsec:reward}; the mastery-based filter uses the same group size. Local resampling launches at most $N_{\text{c}} = 4$ chains per query and runs $N_{\text{r}} = 2$ rounds with $N_{\text{p}} = 2$ proposals per round.
% TODO (authors): add the learning rates, \lambda_{SI}, \beta_{KL} and the hardware.

\textit{Evaluation.} All generated programs are executed with COPT~\cite{copt} and SCIP~\cite{scip} under a time limit of 60\,s. Our models use greedy decoding with a single generation per problem.

\subsection{Main Results}
\label{subsec:main_results}

Table~\ref{tab:or_main_results} reports the results. Built on Qwen3-8B, Step-Opt++ attains an AVG of 81.76\%, which exceeds the strongest baseline, GPT-5 (73.77\%), by 7.99 points and the strongest specialized model, StepORLM+GenPRM (70.24\%), by 11.52 points. It achieves the best accuracy on MAMO EasyLP, MAMO ComplexLP, IndustryOR, and OptiBench and the second-best on OptMATH.

\textit{Performance on complex benchmarks.} The improvements are largest on the benchmarks with complex structure. On MAMO ComplexLP, Step-Opt++ reaches 87.68\%, 18.71 points above the best baseline (GPT-5, 68.97\%). On IndustryOR and OptiBench, it surpasses the best baseline by 10.00 and 10.41 points, respectively. On OptMATH, its accuracy of 44.58\% is 1.20 points below that of GPT-5 and 14.46 points above that of the best specialized model, SIRL (30.12\%). The agentic methods improve DeepSeek-V3 by at most 3.94 points in AVG, and the 8B Step-Opt++ model exceeds the best of them, OptiMUS, by 16.93 points.

\textit{Consistency across backbones.} The gains do not depend on a particular backbone. With the same pipeline, LLaMA-3-8B reaches 75.90\%, 15.06 points above ORLM, which uses the same backbone, and Qwen2.5-7B reaches 77.36\%, 7.98 and 12.63 points above SIRL and OptMATH, both of which are built on Qwen2.5-7B. On Qwen3-8B, Step-Opt++ outperforms Step-Opt and StepORLM by 16.22 and 14.35 points, respectively, and improves on the zero-shot backbone by 47.65 points.

\textit{Contribution of the two stages.} Both stages contribute on every backbone. SFT on the evolved corpus alone yields 67.31\%, 68.22\%, and 71.30\% on LLaMA-3-8B, Qwen2.5-7B, and Qwen3-8B, respectively; the Qwen3-8B SFT model already outperforms every specialized baseline. SI-GRPO then adds 8.59, 9.14, and 10.46 points, with the largest gains on OptMATH (11.45, 15.06, and 24.70 points), whose problems have the longest and most data-heavy descriptions.

\begin{table*}[t]
  \centering
  \caption{Ablation Study of the Evolutionary Data Synthesis, the Training Stages, and the Components of SI-GRPO (Accuracy, \%)}
  \label{tab:ablation}
  \resizebox{\textwidth}{!}{%
    \begin{tabular}{llcccccccc}
      \toprule
      & Variant & NL4Opt & ComplexOR & \makecell{MAMO\\EasyLP} & \makecell{MAMO\\ComplexLP} & IndustryOR & OptiBench & OptMATH & AVG \\
      \midrule
      \multicolumn{10}{l}{\textit{Data synthesis (SFT on 2k instances)}} \\
      Step-Opt++ & Full                 & 89.39 & 38.89 & 87.23 & 54.19 & 39.00 & 63.80 & 18.67 & \textbf{68.32} \\
      \cmidrule{1-10}
      \multirow{3}{*}{\makecell[l]{Framework}}
      & w/o Planner                     & 86.94 & 27.78 & 85.98 & 43.84 & 33.00 & 61.16 & 13.25 & 64.88 \\
      & w/o Desc.\ Reflector            & 86.12 & 38.89 & 85.51 & 53.69 & 37.00 & 61.98 & 17.47 & 66.55 \\
      & w/o Sol.\ Reflector             & 86.12 &  5.56 & 64.95 & 27.09 & 32.00 & 54.05 & 13.25 & 53.82 \\
      \cmidrule{1-10}
      \multirow{6}{*}{\makecell[l]{Evolution\\strategies}}
      & w/o Scenario Shift              & 87.76 &  5.56 & 87.07 & 43.35 & 33.00 & 63.14 & 17.47 & 66.04 \\
      & w/o Parameter Perturbation      & 88.98 & 22.22 & 89.41 & 38.42 & 32.00 & 61.65 & 13.25 & 65.74 \\
      & w/o Variable Transformation     & 86.53 & 11.11 & 87.07 & 47.29 & 33.00 & 61.16 & 16.27 & 65.64 \\
      & w/o Objective Reformulation     & 88.16 & 22.22 & 87.07 & 43.35 & 36.00 & 63.47 & 17.47 & 66.50 \\
      & w/o Constraint Mutation         & 88.98 & 33.33 & 86.45 & 27.59 & 39.00 & 61.16 & 18.67 & 64.43 \\
      & w/o Model \& Impl.\ Refinement  & 89.39 &  5.56 & 87.23 & 34.98 & 36.00 & 63.47 & 18.67 & 65.79 \\
      \midrule
      \multicolumn{10}{l}{\textit{Training (full corpus)}} \\
      \multirow{5}{*}{\makecell[l]{Components}}
      & SFT only                                      & 85.31 & 50.00 & 88.32 & 72.91 & 42.00 & 66.61 & 19.88 & 71.30 \\
      & ~+ GRPO                                       & 93.06 & 66.67 & 94.86 & 73.40 & 49.00 & 75.87 & 40.36 & 79.48 \\
      & ~+ IL-GRPO                                    & 93.06 & 61.11 & 93.77 & 71.43 & 54.00 & 74.55 & 40.36 & 78.73 \\
      & ~+ SI-GRPO, full regeneration                 & 91.84 & 66.67 & 93.93 & 71.92 & 55.00 & 76.36 & 44.58 & 79.69 \\
      & ~+ SI-GRPO, execution-guided (Ours)           & 93.88 & 72.22 & 94.39 & 87.68 & 52.00 & 76.86 & 44.58 & \textbf{81.76} \\
      \bottomrule
    \end{tabular}%
  }
\end{table*}

\subsection{Ablation Studies}
\label{subsec:ablation}

Table~\ref{tab:ablation} ablates the data synthesis pipeline and the training procedure. To isolate the effect of the data, each synthesis variant removes one component from the pipeline, generates a corpus of 2k instances, and fine-tunes the backbone on it with Stage~I only. The training variants all start from the SFT model trained on the full corpus and differ only in Stage~II.

\begin{figure}[t]
    \centering
    \includegraphics[width=1.0\linewidth]{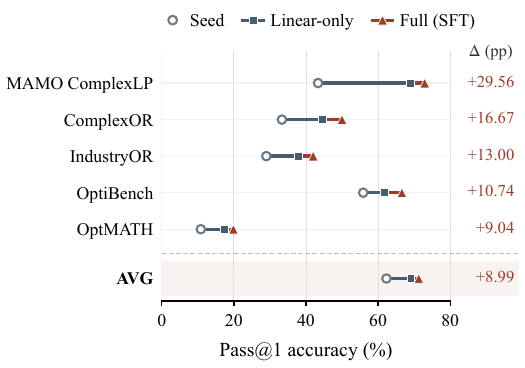}
    \caption{Ablation of the SFT corpus composition on the five complex benchmarks and on the micro-average over all benchmarks. Models are fine-tuned on the seed pool (\textit{Seed}), the linear-only evolved corpus (\textit{Linear-only}), and the full evolved corpus (\textit{Full}). The right column reports $\Delta = \text{Full} - \text{Seed}$ in percentage points (pp).}
    \label{fig:corpus_composition}
\end{figure}

\subsubsection{Data Synthesis Framework}
Removing the Solution Reflector causes the largest drop, from 68.32\% to 53.82\%. Without this check, realizations that execute but deviate from their descriptions enter the corpus, and the model learns these errors even on problems that the full model handles reliably: accuracy falls by 22.28 points on MAMO EasyLP and by 27.10 points on MAMO ComplexLP. Removing the Planner lowers AVG by 3.44 points, with the largest loss on MAMO ComplexLP (10.35 points), which shows that directing evolution toward underrepresented structural features improves the corpus beyond what the same number of instances provides. Removing the Description Reflector lowers AVG by 1.77 points, most visibly on NL4Opt (3.27 points) and OptiBench (1.82 points).

\subsubsection{Evolution Strategies}
Removing any single strategy lowers AVG by 1.82 to 3.89 points, so each strategy contributes to the final corpus. Constraint Mutation has the largest effect: without it, AVG drops by 3.89 points and accuracy on MAMO ComplexLP falls from 54.19\% to 27.59\%, consistent with its role of introducing the logical and nonlinear constraints that characterize complex problems. Model \& Implementation Refinement, the only strategy that leaves the description unchanged, lowers AVG by 2.53 points and MAMO ComplexLP accuracy by 19.21 points when removed, which indicates that pairing a problem with alternative formulations is itself a useful training signal. Parameter Perturbation mainly affects the data-heavy benchmarks, with drops of 15.77 points on MAMO ComplexLP and 5.42 points on OptMATH.

\subsubsection{Corpus Composition}
Fig.~\ref{fig:corpus_composition} shows what the evolved corpus adds to the seed pool. Replacing the seed pool with the full evolved corpus raises AVG by 8.99 points, with gains of 29.56 points on MAMO ComplexLP, 16.67 on ComplexOR, 13.00 on IndustryOR, 10.74 on OptiBench, and 9.04 on OptMATH. The linear-only corpus accounts for most of these gains, and the full corpus, which additionally contains nonlinear instances, improves on it on all five benchmarks.

\subsubsection{Training Procedure}
We compare four variants of Stage~II. \textit{GRPO} optimizes~\eqref{eq:grpo} alone, without local resampling or self-imitation. \textit{IL-GRPO} adds to GRPO an imitation loss on the reference realizations $(\mathcal{M}, \mathcal{I})$ of the training instances, so that the extra supervised signal comes from fixed solutions in the corpus rather than from the policy's own outputs. \textit{SI-GRPO with full regeneration} keeps the self-imitation objective~\eqref{eq:si} but searches for repairs by resampling failed rollouts from scratch, i.e., with the truncation point fixed at the first line, instead of from the execution-guided region $\mathcal{K}(o)$ in~\eqref{eq:cutset}. \textit{SI-GRPO with execution-guided resampling} is the full method.

Plain GRPO raises AVG from 71.30\% to 79.48\%. IL-GRPO reaches 78.73\% and thus does not improve on plain GRPO. SI-GRPO with full regeneration gains only 0.21 points over GRPO. With execution-guided local resampling, SI-GRPO reaches 81.76\%, 2.28 points above GRPO and 2.07 points above full regeneration; on MAMO ComplexLP, it attains 87.68\% compared with 71.92\% for full regeneration. The benefit of SI-GRPO therefore stems from how repairs are found rather than from imitating additional correct outputs: retaining the sound prefix and resampling only the region indicated by execution feedback produces repairs that regeneration from scratch does not.

\begin{table*}[t]
  \centering
  \caption{Inference-Time Scaling of the SFT and SI-GRPO Models (Accuracy, \%). ``Greedy'' Denotes Greedy Decoding; Pass@$k$ Counts a Problem as Solved if at Least One of $k$ Sampled Solutions Is Correct}
  \label{tab:inference_scaling}
  \resizebox{\textwidth}{!}{%
    \begin{tabular}{llcccccccc}
      \toprule
      Decoding & Model & NL4Opt & ComplexOR & \makecell{MAMO\\EasyLP} & \makecell{MAMO\\ComplexLP} & IndustryOR & OptiBench & OptMATH & AVG \\
      \midrule
      \multirow{2}{*}{Greedy}
      & SFT     & 85.31 & 50.00 & 88.32 & 72.91 & 42.00 & 66.61 & 19.88 & 71.30 \\
      & SI-GRPO & 93.88 & 72.22 & 94.39 & 87.68 & 52.00 & 76.86 & 44.58 & 81.76 \\
      \midrule
      \multirow{2}{*}{Pass@2}
      & SFT     & 87.76 & 66.67 & 91.59 & 74.88 & 45.00 & 71.40 & 27.11 & 75.24 \\
      & SI-GRPO & 94.29 & 77.78 & 95.33 & 89.66 & 51.00 & 77.36 & 47.59 & 82.72 \\
      \midrule
      \multirow{2}{*}{Pass@4}
      & SFT     & 92.24 & 66.67 & 92.21 & 79.80 & 55.00 & 73.72 & 37.35 & 78.58 \\
      & SI-GRPO & 95.92 & 77.78 & 96.42 & 92.12 & 57.00 & 79.34 & 56.63 & 85.19 \\
      \midrule
      \multirow{2}{*}{Pass@8}
      & SFT     & 93.06 & 66.67 & 94.86 & 81.77 & 56.00 & 75.54 & 45.78 & 81.05 \\
      & SI-GRPO & 96.73 & 77.78 & 96.11 & 93.10 & 62.00 & 80.00 & 63.25 & 86.31 \\
      \midrule
      \multirow{2}{*}{Pass@16}
      & SFT     & 95.92 & 83.33 & 95.79 & 82.27 & 64.00 & 78.18 & 57.83 & 84.13 \\
      & SI-GRPO & 96.73 & 83.33 & 96.57 & 93.60 & 64.00 & 80.83 & 64.46 & 87.01 \\
      \bottomrule
    \end{tabular}%
  }
\end{table*}

\begin{figure}[t]
    \centering
    \includegraphics[width=1.0\linewidth]{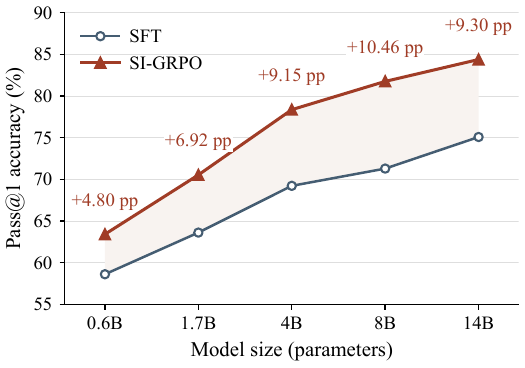}
    \caption{Micro-averaged accuracy of the SFT and SI-GRPO models across Qwen3 model sizes from 0.6B to 14B. Annotations give the gain of SI-GRPO over SFT.}
    \label{fig:model_scaling}
\end{figure}

\subsection{Analysis}
\label{subsec:analysis}

\subsubsection{Model Size}
Fig.~\ref{fig:model_scaling} compares SFT and SI-GRPO on Qwen3 backbones from 0.6B to 14B, all trained with the same pipeline. Accuracy increases monotonically with model size for both methods, and SI-GRPO outperforms SFT at every size. The gain grows from 4.80 points at 0.6B to 10.46 points at 8B and remains at 9.30 points at 14B. This trend is consistent with the design of local resampling, which depends on failed rollouts that contain a sound prefix; such near-misses are more frequent for stronger warm-up policies.

\subsubsection{Inference-Time Scaling}
Table~\ref{tab:inference_scaling} compares the two models under repeated sampling. With greedy decoding, SI-GRPO (81.76\%) already exceeds SFT at pass@8 (81.05\%), so a single generation of the SI-GRPO model is worth about eight samples from the SFT model. As $k$ increases, SFT benefits more from additional samples and the gap in AVG narrows from 10.46 to 2.88 points at pass@16. Nevertheless, SI-GRPO matches or exceeds SFT on every benchmark at every $k$, and at pass@16 it still leads by 11.33 points on MAMO ComplexLP and 6.63 points on OptMATH. On these benchmarks, SI-GRPO therefore solves problems that the SFT model does not solve even with 16 samples, rather than only concentrating probability mass on solutions the SFT model can already reach.

\begin{table}[ht]
  \centering
  \caption{Statistics of Local Resampling During SI-GRPO Training}
  \label{tab:repair_stats}
  \footnotesize
  \renewcommand{\arraystretch}{1.08}
  \setlength{\tabcolsep}{3pt}
  \begin{tabular*}{\linewidth}{@{\extracolsep{\fill}}lr@{}}
    \toprule
    \multicolumn{2}{@{}l}{\textit{Rollout outcomes}} \\
    \midrule
    Failed rollouts                               & 17.6\% \\
    \quad \textsc{Fmt} / \textsc{Exec} / \textsc{Sem}  & 0.8\% / 17.4\% / \textbf{81.8\%} \\
    \midrule
    \multicolumn{2}{@{}l}{\textit{Search cost}} \\
    \midrule
    Chains used (of bound)                        & 25.8\% \\
    Proposals used (of bound)                     & 22.6\% \\
    Retained prefix                               & 50.5\% \\
    Suffix cost (of $G$ rollouts)                 & \textbf{22.4\%} \\
    \midrule
    \multicolumn{2}{@{}l}{\textit{Repair}} \\
    \midrule
    Chains repaired                               & \textbf{36.6\%} \\
    \quad in Round 1 / 2                          & 66.4\% / 33.6\% \\
    Repairs from \textsc{Fmt} / \textsc{Exec} / \textsc{Sem} & 0.9\% / 18.8\% / \textbf{80.3\%} \\
    Tie transitions                               & 76.4\% \\
    Zero-correct groups rescued                   & \textbf{11.5\%} \\
    \bottomrule
  \end{tabular*}
\end{table}

\begin{figure*}[t]
\centering
\setlength{\parindent}{0pt}
\definecolor{errC}{HTML}{C0392B}
\definecolor{okC}{HTML}{1E8449}
\tcbset{
  csbox/.style={
    colframe=gray!70!black, coltitle=titleC, colbacktitle=gray!10,
    colback=white, boxrule=0.8pt, sharp corners,
    left=3pt, right=3pt, top=1pt, bottom=1pt,
    fonttitle=\small\bfseries, halign title=flush center, fontupper=\footnotesize},
  cshead/.style={
    colframe=gray!70!black, colback=gray!10, boxrule=0.8pt, sharp corners,
    left=2pt, right=2pt, top=1pt, bottom=1pt, halign=flush center,
    fontupper=\small\bfseries\color{titleC}}
}
\lstdefinestyle{csstyle}{
  basicstyle=\ttfamily\fontsize{6.4pt}{7.4pt}\selectfont\color{modelC},
  breaklines=false, aboveskip=1pt, belowskip=0pt,
  moredelim=**[is][\color{errC}\bfseries]{@}{@},
  moredelim=**[is][\color{okC}\bfseries]{~}{~}
}
\begin{tcolorbox}[
    colframe=gray!60, colback=outerBg, boxrule=1.5pt, arc=4pt,
    left=3pt, right=3pt, top=3pt, bottom=3pt, boxsep=0pt, width=\linewidth]

% ---------------- Problem description ----------------
\begin{tcolorbox}[csbox,
  title={Problem Description $q = ({\color{scenarioC}\mathcal{S}}, {\color{paramC}\mathcal{P}}, {\color{varC}\mathcal{V}}, {\color{objC}\mathcal{O}}, {\color{constC}\mathcal{C}})$ \quad(MAMO ComplexLP \#189)},
  fontupper=\small]
\begin{minipage}[c]{0.765\linewidth}
\tS{The Chinese University of Hong Kong, Shenzhen decides to build a circular fountain on the campus.} \tO{The school wants the fountain to be round and as large as possible,} \tC{but it must be restricted in a polygonal construction field,} \tP{which is given by the following points: $(0,1)$, $(0,6)$, $(4,10)$, $(8,10)$, $(11,7)$, $(11,4)$, $(7,0)$, and $(1,0)$; the unit is m.} \tV{Give an optimization formulation and find the maximal area.} Keep your answer in four significant digits.

\smallskip
\textbf{Ground truth:} $y^* = 66.37$ ($r^* = 4.596$).
\end{minipage}\hfill
\begin{minipage}[c]{0.215\linewidth}
\centering
\begin{tikzpicture}[scale=0.155]
  \draw[step=1, gray!20, very thin] (-0.5,-0.5) grid (11.5,10.5);
  \draw[paramC, thick, fill=paramC!8]
    (0,1)--(0,6)--(4,10)--(8,10)--(11,7)--(11,4)--(7,0)--(1,0)--cycle;
  \foreach \p in {(0,1),(0,6),(4,10),(8,10),(11,7),(11,4),(7,0),(1,0)}
    \fill[paramC] \p circle (0.22);
  \draw[okC, thick, fill=okC!15] (5.904,5.404) circle (4.596);
  \fill[okC] (5.904,5.404) circle (0.2);
  \draw[okC, ->, >=stealth] (5.904,5.404) -- ++(-4.596,0)
      node[midway, above=-1pt, font=\tiny] {$r^*$};
\end{tikzpicture}
\end{minipage}
\end{tcolorbox}

\vspace{-2pt}

% ---------------- Three columns ----------------
\begin{tcbraster}[raster columns=3, raster equal height=rows,
  raster column skip=4pt, raster row skip=3pt, raster left skip=0pt, raster right skip=0pt]

% ---- headers
\begin{tcolorbox}[cshead]SFT\end{tcolorbox}
\begin{tcolorbox}[cshead]GRPO\end{tcolorbox}
\begin{tcolorbox}[cshead]SI-GRPO (ours)\end{tcolorbox}

% ---- mathematical models
\begin{tcolorbox}[csbox, title={Mathematical Model ${\color{modelC}\mathcal{M}}$}]
{\color{modelC}
$\displaystyle\max\; z \quad \text{s.t.}\;\; z \ge \pi r^2,$\\[1pt]
${\color{errC}(x - x_k)^2 + (y - y_k)^2 \ge r^2}$, $\forall$ \textcolor{errC}{\textbf{vertex}} $k$}

\smallskip
{\raggedright\color{errC}\scriptsize\textit{Keeps the center away from the vertices rather than from the edges, so the circle is not confined to the field.}\par}
\end{tcolorbox}
\begin{tcolorbox}[csbox, title={Mathematical Model ${\color{modelC}\mathcal{M}}$}]
{\color{modelC}
$\displaystyle\max\; \pi r^2 \quad \text{s.t.}\;\; \forall$ edge $k$:\\[1pt]
${\color{errC}-r\|\mathbf{n}_k\| \le a_k x_c + b_k y_c - c_k \le r\|\mathbf{n}_k\|}$}

\smallskip
{\raggedright\color{errC}\scriptsize\textit{Splitting $|d_k| \ge r$ yields $|d_k| \le r$ (direction reversed), and the line offset $c_k$ has the wrong sign.}\par}
\end{tcolorbox}
\begin{tcolorbox}[csbox, title={Mathematical Model ${\color{modelC}\mathcal{M}}$}]
{\color{modelC}
$\displaystyle\max\; \pi r^2 \quad \text{s.t.}\;\; \forall$ edge $k$:\\[1pt]
${\color{okC}\dfrac{|a_k c_x + b_k c_y + c_k|}{\sqrt{a_k^2 + b_k^2}} \ge r}$}

\smallskip
{\raggedright\color{okC}\scriptsize\textit{Distance from the center to every edge line is at least $r$.}\par}
\end{tcolorbox}

% ---- solver code
\begin{tcolorbox}[csbox, title={Solver Code ${\color{modelC}\mathcal{I}}$}, top=-3pt, bottom=-1pt]
\begin{lstlisting}[style=csstyle]
for (xi, yi) in polygon_points:
    model.addConstr(
      @(x-xi)**2 + (y-yi)**2 >= r**2@)
model.addConstr(area >= math.pi*r**2)
model.setObjective(area,
                   sense=COPT.MAXIMIZE)
\end{lstlisting}
\end{tcolorbox}
\begin{tcolorbox}[csbox, title={Solver Code ${\color{modelC}\mathcal{I}}$}, top=-3pt, bottom=-1pt]
\begin{lstlisting}[style=csstyle]
a = y2 - y1;  b = x1 - x2
@c = y2*x1 - y1*x2@
model.addCons(a*x_c + b*y_c + c
       @>= -r@ * (a**2 + b**2)**0.5)
model.addCons(a*x_c + b*y_c + c
       @<=  r@ * (a**2 + b**2)**0.5)
\end{lstlisting}
\end{tcolorbox}
\begin{tcolorbox}[csbox, title={Solver Code ${\color{modelC}\mathcal{I}}$}, top=-3pt, bottom=-1pt]
\begin{lstlisting}[style=csstyle]
def point_to_line_distance(px, py,
                           p1, p2):
  return ~abs~((p2[1]-p1[1])*px
         - (p2[0]-p1[0])*py
         + p2[0]*p1[1] - p2[1]*p1[0])
    / ((p2[0]-p1[0])**2
       + (p2[1]-p1[1])**2)**0.5
model.addCons(~point_to_line_distance(~
       ~cx, cy, (x1,y1), (x2,y2)) >= r~)
\end{lstlisting}
\end{tcolorbox}

% ---- outputs
\begin{tcolorbox}[csbox, title={Output $\hat{y}$}, halign=flush center]
{\color{errC}\bfseries $\times$ Execution error}\\
{\scriptsize\texttt{TypeError}: nonconvex quadratic constraint rejected}
\end{tcolorbox}
\begin{tcolorbox}[csbox, title={Output $\hat{y}$}, halign=flush center]
{\color{errC}\bfseries $\times$ Infeasible}\\
{\scriptsize solver returns no solution}
\end{tcolorbox}
\begin{tcolorbox}[csbox, title={Output $\hat{y}$}, halign=flush center]
{\color{okC}\bfseries $\checkmark\;\hat{y} = 66.37$}\\
{\scriptsize $r = 4.596$, matches $y^*$}
\end{tcolorbox}
\end{tcbraster}

\end{tcolorbox}

\vspace{0pt}
\centering\small
{\color{errC}\rule{6pt}{6pt}} Erroneous formulation / code \quad
{\color{okC}\rule{6pt}{6pt}} Correct formulation / code \quad
{\color{modelC}\rule{6pt}{6pt}} Model \& Code

\caption{Case study on MAMO ComplexLP instance \#189, which asks for the largest circular fountain inside an octagonal field (ground truth $y^* = 66.37$). All three models identify the same decision variables, the center and the radius, and differ only in how they express the containment constraint. SFT bounds the distance from the center to the polygon \emph{vertices}, which does not confine the circle and yields a nonconvex quadratic constraint that the solver rejects. GRPO correctly reasons about the distances to the edges, but when splitting the absolute value it reverses the inequality to $|d_k| \le r$ and flips the sign of the line offset, so the model is infeasible. SI-GRPO implements the point-to-edge distance directly and recovers the optimal area.}
\label{fig:case_study}
\end{figure*}

\subsubsection{Behavior of Local Resampling}
Table~\ref{tab:repair_stats} summarizes local resampling over the course of SI-GRPO training, which samples 52{,}480 original rollouts in total. The table is organized into three groups.

\textit{Rollout outcomes.} Of the original rollouts, 17.6\% fail. The second row splits these failures by feedback state: 81.8\% are semantic (\textsc{Sem}), i.e., the program executes but returns a wrong value, 17.4\% are execution errors (\textsc{Exec}), and only 0.8\% are format failures (\textsc{Fmt}). The prevalence of semantic errors justifies admitting truncation points in the formulation for \textsc{Sem} states in~\eqref{eq:cutset}.

\textit{Search cost.} The search uses only a fraction of its budget. ``Chains used'' and ``Proposals used'' relate the observed counts to their upper bounds: 6{,}757 chains are launched, 1.03 per query or 25.8\% of the bound $N_{\text{c}} = 4$, and 23{,}742 proposals are generated, 3.62 per query or 22.6\% of the bound $N_{\text{c}} N_{\text{r}} N_{\text{p}} = 16$. ``Retained prefix'' is the average share of each proposal occupied by the retained prefix, which is 50.5\%, so only about half of each proposal is newly generated. ``Suffix cost'' converts the regenerated suffixes into equivalent full generations: they amount to 1.79 full outputs per query, i.e., 22.4\% of the $G = 8$ rollouts already sampled per group.

\textit{Repair.} Of all chains, 36.6\% end in a verified repair, 2{,}473 in total, and two thirds of these succeed within the first round, with a mean of 1.34 rounds. ``Repairs from'' gives the feedback state immediately preceding each successful repair: 80.3\% transition to a correct solution from \textsc{Sem}, so most repairs correct a semantic error in the formulation or its implementation rather than a runtime error. ``Tie transitions'' are accepted proposals that leave the feedback state unchanged, which~\eqref{eq:accept} admits only because it accepts ties. They account for 76.4\% of the 11{,}728 accepted transitions and keep chains moving across reward plateaus; a further 2.4\% move from \textsc{Exec} to \textsc{Sem}, after which the truncation region extends to the formulation. Finally, ``zero-correct groups rescued'' counts the groups in which no original rollout is correct but at least one chain finds a repair: local resampling rescues 47 of these 408 groups (11.5\%).

\begin{table}[ht]
  \centering
  \caption{Accuracy (\%) and Gains (pp) Stratified by Problem Description Length Tertiles Across All Benchmarks}
  \label{tab:length_gain}
  \footnotesize
  \renewcommand{\arraystretch}{1.1}
  \setlength{\tabcolsep}{3pt}
  \begin{tabular*}{\linewidth}{@{\extracolsep{\fill}}lrrrrrr@{}}
    \toprule
    Length (words) & \#Inst. & SFT & GRPO & SI-GRPO & $\Delta_{\text{SFT}}$ & $\Delta_{\text{GRPO}}$ \\
    \midrule
    Short ($\le 119$)       & 663     & 79.94 & 87.48 & 87.33 & $+$7.39          & $-$0.15 \\
    Medium ($120\text{--}191$) & 658  & 79.33 & 85.87 & 88.15 & $+$8.81          & $+$2.28 \\
    Long ($\ge 192$)        & 658     & 54.56 & 65.05 & 69.76 & \textbf{$+$15.20} & \textbf{$+$4.71} \\
    \midrule
    Overall                 & 1{,}979 & 71.30 & 79.48 & 81.76 & $+$10.46         & $+$2.27 \\
    \bottomrule
  \end{tabular*}
\end{table}

\subsubsection{Problem Length}
Table~\ref{tab:length_gain} stratifies all 1{,}979 problems into tertiles of description length. Accuracy decreases with length for all three models, most sharply from medium to long problems. The gain of SI-GRPO over SFT increases with length, from 7.39 points on short problems to 15.20 points on long ones. Relative to plain GRPO, SI-GRPO performs on par on short problems and gains 2.28 and 4.71 points on medium and long problems, respectively. Long descriptions involve more parameters and constraints, so a rollout is more likely to contain an isolated error within an otherwise sound solution, which is precisely the type of failure that local resampling repairs by retaining the correct prefix.

\subsection{Case Study}
\label{sec:case_study}

Fig.~\ref{fig:case_study} compares the outputs of the SFT, GRPO, and SI-GRPO models on instance \#189 of MAMO ComplexLP, which asks for the largest circular fountain that fits inside an octagonal construction field. The optimal circle is the largest circle inscribed in the octagon, with radius $r^* = 4.596$ and area $y^* = 66.37$. All three models choose the same decision variables, namely the center and the radius of the circle, and the same objective. They differ only in how they express the requirement that the circle lie within the field, which is the step that decides whether the formulation is correct.

The SFT model requires the center to be at least $r$ away from each \emph{vertex} of the polygon. This condition does not confine the circle to the field, and the resulting nonconvex quadratic constraints are rejected by the solver, so the program terminates with an execution error. The GRPO model identifies the correct condition, namely that the distance from the center to every \emph{edge} is at least $r$, but implements it incorrectly. When splitting the absolute value $|d_k| \ge r$ into linear inequalities, it writes $-r \le d_k \le r$, which reverses the direction of the constraint, and it also negates the offset of each edge line. The program runs, but the model is infeasible. This is the kind of near-miss that local resampling targets: the modeling idea is sound, and the error is confined to a few lines of the implementation. SI-GRPO expresses the edge distance through an explicit point-to-line distance function and obtains $\hat{y} = 66.37$, which matches the ground truth. Under GRPO, an instance on which no sampled rollout implements such a constraint correctly yields no positive example. SI-GRPO can still obtain one by retaining the sound prefix of a failed rollout and regenerating only the faulty suffix, and by imitating the verified repair it learns to produce the correct implementation in a single greedy generation.
\section{Conclusion}
\label{sec:conclusion}

This paper presented Step-Opt++, a framework for LLM-based optimization modeling that learns only from verified experience, both when training data are generated and when the policy is trained. Evolutionary Data Synthesis, steered by a complexity-aware Planner, evolves a small seed pool into a structurally diverse corpus, and a Dual-Reflector removes silent failures, that is, instances that execute without error but deviate from the intended specification. After a supervised warm-up, SI-GRPO addresses the scarcity of positive signal on hard problems: failed rollouts are repaired by execution-guided local resampling, and solver-verified repairs are imitated with difficulty-aware weights, so that solutions found by search are distilled into single-pass generation. With a single greedy generation, Step-Opt++ built on Qwen3-8B reaches 81.76\% on seven benchmarks, 11.52 points above the strongest specialized model. Its largest gains over GRPO arise on the longest problems, and imitating reference solutions or repairing failures by full regeneration yields no comparable improvement, which indicates that the benefit lies in how repairs are found.

% \section*{Acknowledgments}
% This should be a simple paragraph before the References to thank those individuals and institutions who have supported your work on this article.

\bibliographystyle{IEEEtran}
\bibliography{paper}

\vfill

\end{document}